\documentclass[lettersize,journal]{IEEEtran}
\usepackage{amsmath,amsfonts}
\usepackage{algorithmic}
\usepackage{algorithm}
\usepackage{array}
\usepackage{stfloats}
\usepackage[caption=false,font=footnotesize,labelfont=sf,textfont=sf]{subfig}
\usepackage{textcomp}
\usepackage{stfloats}
\usepackage{url}
\usepackage{verbatim}
\usepackage{graphicx}
\usepackage{cite}
\usepackage{xcolor}
\usepackage{booktabs}
\usepackage{multirow}
\usepackage{tabularx}
\usepackage{makecell}
\usepackage{amssymb}
\usepackage{colortbl}
\begin{document}

\title{RADI: Reasoning Anchor Guided Implicit Chain-of-Thought Distillation for
Conversational Stance Detection}

\author{Kunjie Qian, Hui Ma$^{*}$, Xiaodong Zhang, Jinpeng Hu, and Zenglin Shi
\thanks{Kunjie Qian, Hui Ma (Corresponding author), Xiaodong Zhang, Jinpeng Hu, and Zenglin Shi are with the School of Computer Science and Information Engineering, Hefei University of Technology, Hefei 230601, China (e-mail: kjqian@mail.hfut.edu.cn; huima@hfut.edu.cn; xiaodongzhang@mail.hfut.edu.cn; jinpenghu@hfut.edu.cn; zenglin.shi@\allowbreak hfut.edu.cn).}}


\markboth{Journal of \LaTeX\ Class Files,~Vol.~14, No.~8, August~2021}%
{Shell \MakeLowercase{\textit{et al.}}: A Sample Article Using IEEEtran.cls for IEEE Journals}

\maketitle

\begin{abstract}
Conversational stance detection (CSD) remains challenging as targets are often referenced indirectly, while stances are implicitly conveyed through contextual and pragmatic cues across multiple conversational turns. Although the Chain-of-Thought (CoT) prompt enables large language models (LLMs) to perform multi-step reasoning, unconstrained reasoning may fail to follow the structured decision process required by CSD. Moreover, explicit rationale generation incurs substantial inference overhead. 
To this end, we propose \textbf{RADI}, a \textbf{R}easoning \textbf{A}nchor guided implicit CoT \textbf{DI}stillation framework for CSD.
We first design a structured CoT prompt that decomposes CSD into three reasoning stages to guide a teacher LLM in producing task-aligned rationales.
From quality-filtered teacher outputs, we extract hidden states at the boundaries of the three reasoning stages and the final answer position as four compact reasoning anchors.
We then align these anchors with progressively deeper student layers, transferring stage-wise reasoning and final decision information into the student's internal representations. Together with output-level logit distillation and ground-truth label supervision, this approach enables the student to predict stances directly without generating explicit rationales at inference time. 
Extensive experiments on the MT-CSD and C-MTCSD datasets demonstrate that RADI\footnote{\url{https://github.com/HFUT-ACCLab/RADI-CSD}} outperforms baselines in in-target stance detection and achieves competitive performance in cross-target scenarios, highlighting its generalization to unseen targets while eliminating inference-time CoT overhead.
\end{abstract}


\section{Introduction}
\IEEEPARstart{S}{ocial} media conversation threads have become a primary venue where individuals express their attitudes and convey diverse emotions.
Within this interactive discourse, conversational stance detection (CSD) aims to identify the stance expressed by each comment toward a specified target \cite{xiang2026not, li2026stanceagent, ding2025zero}. 
With the rapid proliferation of online social platforms, CSD has become increasingly important for public opinion analysis and affective discourse mining \cite{huang2026survey}.
Fundamentally, the stance conveyed by a given comment is rarely an isolated lexical verdict; rather, it reflects an implicit attitude embedded in its contextual relation to prior turns and the target, frequently signaled through sarcasm, mockery, questioning, and other pragmatic and affective cues distributed across turns \cite{li2023improved,zhai2025implicit,liang2024fusion}.
Existing approaches primarily focus on modeling conversational context and dependencies. 
For example, Branch-BERT \cite{li2023improved} encodes conversation context with BERT to provide contextualized representations for comments, while GLAN \cite{niu2024challenge} combines global and local attention to capture long- and short-range dependencies in multi-turn threads. 
However, merely encoding conversational context does not inherently resolve the underlying reasoning required for stance detection. This limitation is particularly evident when the target is mentioned indirectly and the intended stance is conveyed through implicit emotional expressions, reply relations, or sarcasm established in preceding turns. Consequently, effectively detecting stances in conversations requires reasoning to decode these intricate contextual and implicit meanings.
\begin{figure}[t]
\centering
\subfloat[Example on the Bitcoin target]{\includegraphics[width=1.7in]{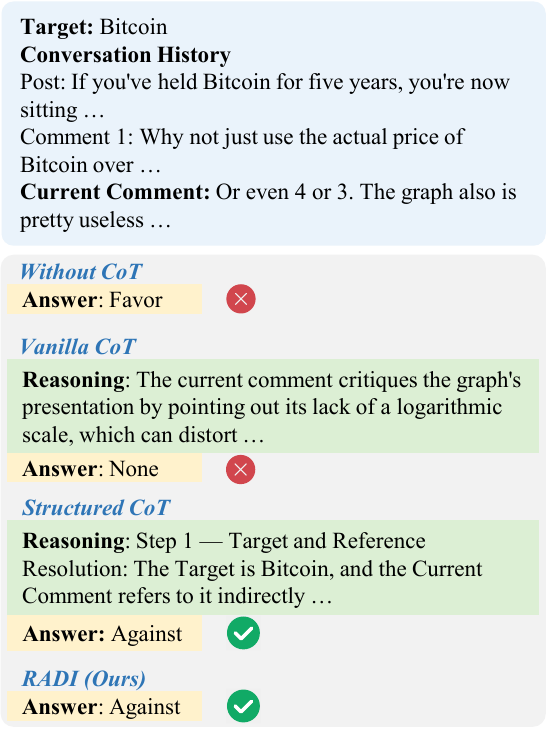}%
\label{fig:1a}}
\hspace{1mm}
\subfloat[$F_{avg}$ on the C-MTCSD dataset]{\includegraphics[width=1.7in]{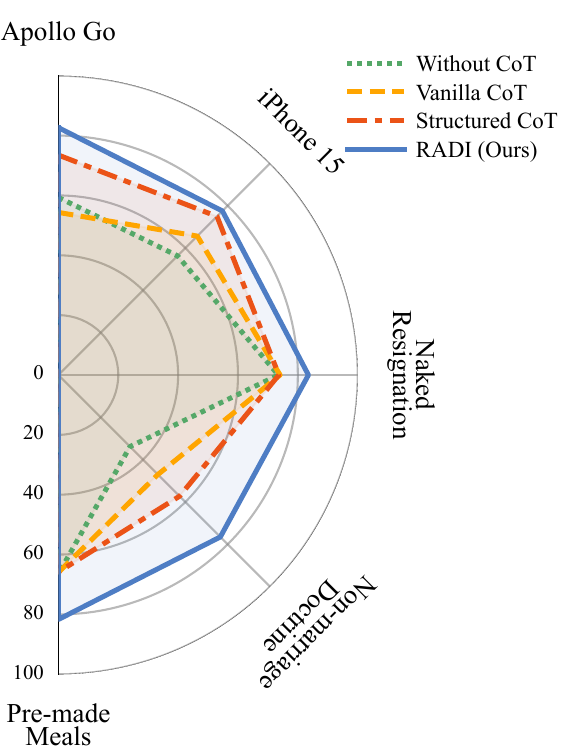}%
\label{fig:1b}}
\caption{Comparison of different reasoning strategies for CSD.}
\label{fig:1}
\end{figure}

Recent advances in Chain-of-Thought (CoT) prompting have demonstrated the potential of large language models (LLMs) to perform complex reasoning \cite{zhang2025cot, wang2026efficient}, motivating their application to stance detection and showing promise across affective computing tasks more broadly \cite{wan2026empathetic,lai2025rvisa}.
Gatto et al. \cite{gatto2023chain} leveraged CoT-generated rationales and subsequently incorporated them into a RoBERTa-based stance detector, while MRGKD \cite{wang2025more} organizes multi-agent reasoning into a graph to capture implicit relations within the conversation history. 
Despite these advances, most existing methods do not explicitly constrain the reasoning process with the step-wise decision structure of CSD. 
Without such structured guidance, unconstrained CoT reasoning frequently skips target grounding, misinterprets pragmatic intentions, or is misled by superficial lexical cues.
As illustrated in Fig.~\ref{fig:1}\subref{fig:1a}, vanilla CoT focuses only on the surface critique of the graph and fails to ground this critique in its relation to Bitcoin, thereby prematurely predicting the ``none'' label.
Moreover, Fig.~\ref{fig:1}\subref{fig:1b} shows that vanilla CoT yields inconsistent improvements and can even perform worse than direct inference without CoT, consistent with recent findings on the fragility of unconstrained CoT reasoning \cite{chen2026deep}. These observations highlight the need for structured CoT reasoning tailored to CSD.

While structured CoT yields more reliable and task-aligned reasoning, it requires LLMs to generate intermediate steps prior to predicting the final stance. 
This additional generation increases token consumption, inference latency, and deployment costs \cite{xia2025tokenskip, shen2025dast, jiang2026drp}, making it prohibitive for large-scale, streaming social media analysis.
Moreover, explicit rationales frequently introduce redundant verbalization and textual noise \cite{munkhbat2025self}.
Explicitly distilling such structured reasoning into a smaller student incurs decoding overhead at inference and leaves predictions vulnerable to errors in generated rationales.
From a cognitive perspective, experienced human communicators often perceive interpersonal stances through rapid, internalized intuition rather than tedious explicit rationalization.
Therefore, it is desirable to distill the teacher's structured reasoning into the hidden representations of a student model during training, enabling effective stance detection without explicit rationale generation at inference time.

To this end, we propose \textbf{RADI}, a \textbf{R}easoning \textbf{A}nchor guided implicit CoT \textbf{DI}stillation framework for CSD. 
We first construct a structured CoT prompt containing three stages, i.e., target and reference resolution, conversational meaning interpretation, and directional stance decision. 
This design decomposes the CSD task into explicit reasoning steps, guiding the teacher LLM to systematically analyze conversational context and interpret implicit expressions.
After filtering teacher rationales based on structural validity and answer correctness, we extract the hidden states at the boundaries of the three reasoning stages and the final answer position to form four compact reasoning anchors.
These anchors capture information from the conversational input and the teacher's preceding analysis.
We then perform implicit reasoning distillation by aligning these four anchors with progressively deeper student layers.
Beyond feature-level alignment, we incorporate output-level logit distillation alongside cross-entropy loss to combine soft distribution matching with ground-truth label supervision.
During inference, the student model directly predicts the stance label without generating intermediate reasoning steps.

Our contributions are summarized as follows:
\begin{itemize}
\item We propose RADI, an implicit CoT distillation framework for CSD that transfers structured teacher reasoning to a student through multi-depth representation alignment and logit distillation, enabling direct stance prediction without explicit rationale at inference.
\item We design a structured CoT prompt that decomposes CSD into three reasoning stages and extract hidden states at the stage boundaries and the final answer position as four compact reasoning anchors, which are aligned with progressively deeper student layers.

\item Extensive experiments on two datasets demonstrate that RADI outperforms baselines in in-target stance detection and achieves competitive performance in cross-target scenarios, validating the effectiveness of reasoning anchor guided distillation and its generalization to unseen targets.
\end{itemize}

\section{Related Work}
\subsection{Conversational Stance Detection}
Stance detection aims to determine the attitude expressed in a text toward a specific target \cite{mohammad2016semeval}. In earlier work, JointCL \cite{liang2022jointcl} combines stance contrastive learning (CL) with target-aware prototypical graph CL for zero-shot stance detection. KEPrompt \cite{huang2023knowledge} incorporates external knowledge into prompt tuning to enrich relational cues between the text and the target.
With the advent of LLMs, recent efforts have shifted toward harnessing their reasoning capabilities to capture complex stance logic.
Specifically, FOLAR \cite{dai2025large} elicits first-order logic rules through CoT prompting and integrates them into logic tensor networks, reducing reliance on manually specified rules.
CIRF \cite{zhang2026induce} abstracts instance-level logical outputs into transferable reasoning patterns to improve zero-shot generalization.
While these methods advance single-text stance detection, they overlook multi-turn contextual dependencies in conversations.

CSD extends stance detection from isolated texts to conversation threads. As in other conversational affective computing tasks such as emotion recognition \cite{ma2024sdt,ERMoV} and empathetic response generation \cite{empRL,CECoT}, it requires the joint interpretation of the current utterance and its preceding dialogue history. Early studies focused on modeling dialogue context. For example, Li et al. \cite{li2023improved} introduced Branch-BERT to encode contextual information from conversation threads. Niu et al. \cite{niu2024challenge} proposed a global-local attention network to capture long- and short-range conversational dependencies. Recent methods leverage LLMs to infer conversational relationships and implicit meanings. 
MRGKD \cite{wang2025more} aggregates multi-agent analytical outputs into relational graphs for knowledge transfer to compact detectors. 
KITE-CSD \cite{meng2026kite} incorporates coreference resolution, conversation structure, and topic–target relations to improve contextual understanding. 
FIRE \cite{yin2026fine} integrates rhetorical, referential, and cross-turn stance cues with commonsense knowledge into explicit reasoning chains for zero-shot CSD. 
Despite these advances, existing LLM-based CSD methods still externalize reasoning into graphs, structural cues, or explicit chains rather than reshaping a compact model's internal representations.
In this work, we design a structured three-stage CoT prompt for CSD and propose RADI, an implicit CoT distillation framework that internalizes
the teacher's reasoning into layer-wise student representations.

\subsection{Implicit Chain-of-Thought Distillation}
CoT distillation uses rationales from a teacher model to improve the capabilities of student models. 
Explicit CoT distillation approaches train students to generate intermediate reasoning steps before final answers.
For instance, Fine-tune-CoT \cite{ho2023large} fine-tunes smaller student models on CoT trajectories from a teacher and enriches supervision with diverse rationales.
SCOTT \cite{wang2023scott} combines contrastive decoding with counterfactual training to improve consistency between rationales and answers.
KPOD \cite{feng2024keypoint} emphasizes key reasoning tokens and progressively extends training from the final reasoning steps to complete rationales. 
More recently, MI-Distillation \cite{lan2026mi} generates diverse reasoning trajectories through model interpolation and selects informative ones suited to the student's learning capacity. 
While these methods effectively exploit textual reasoning, retaining explicit intermediate steps requires additional autoregressive decoding, increasing token consumption and response latency \cite{chen2025skip, xia2025tokenskip}, which motivates implicit CoT distillation.

Implicit CoT distillation aims to preserve the benefits of reasoning supervision while reducing or eliminating explicit rationale generation. 
Deng et al. \cite{deng2024explicit} progressively removed explicit reasoning steps during fine-tuning so that models produce answers without intermediate textual rationales.
CODI \cite{shen2025codi} uses self-distillation to align hidden representations from explicit and implicit reasoning, compressing textual CoT into continuous representations. 
SIM-CoT \cite{wei2026sim} introduces an auxiliary decoder that supervises latent reasoning tokens with their corresponding explicit steps during training. 
However, these methods mainly rely on progressive step removal, self-distillation, or multi-step latent token decoding rather than transferring structured reasoning from a stronger teacher into student layers.
In contrast, our RADI framework implicitly distills reasoning anchors from a teacher LLM into progressively deeper student layers alongside answer logit distillation. This enables the student to internalize contextual and pragmatic reasoning and predict stances directly without generating explicit rationales at inference.

\section{Methodology}
\subsection{Overview}
\textbf{Task Definition.} A conversation $C=(u_1,u_2,\ldots,u_n)$ consists of $n$ chronologically ordered utterances, where $u_1$ denotes the source post and the subsequent utterances correspond to reply comments. For each utterance $u_i$, its preceding conversational context is denoted as $c_i=(u_1,u_2,\ldots,u_{i-1})$. Given a specific target $t$, the goal of CSD is to predict the stance label of $u_i$ toward $t$ based on $u_i$ and its conversational context $c_i$.

\begin{figure*}[t]
  \centering
\includegraphics[width=0.85\linewidth]{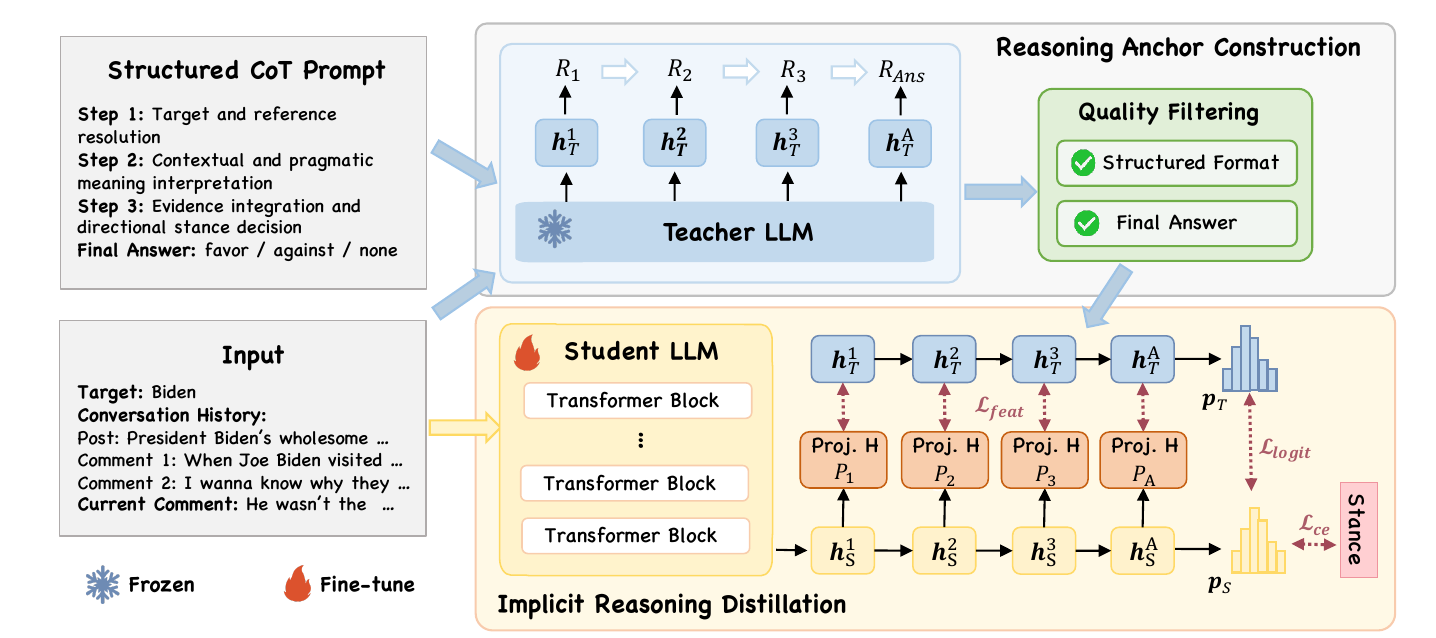}
  \caption {Overview of the proposed RADI framework. Structured CoT prompt guides the teacher LLM to generate reasoning rationales alongside the predicted stance; Reasoning anchor construction yields four reasoning anchors at the three reasoning stage boundaries as well as the final answer position; Implicit reasoning distillation aligns these four reasoning anchors with progressively deeper student layers.}
  \label{fig:RADI framework}
\end{figure*}

\textbf{RADI Framework.} The architecture of our proposed RADI is illustrated in Fig.~\ref{fig:RADI framework}. We first construct a structured CoT prompt to guide a teacher LLM in generating multi-step reasoning rationales alongside the final stance detection. Specifically, the prompt guides the teacher's reasoning to explicitly attend to contextual information and implicit expressions, such as sarcasm and mockery, that dictate the intended stance. Next, we extract the hidden states at the three reasoning stage boundaries and the final answer position from the teacher's final Transformer layer, yielding four compact reasoning anchors for each quality-filtered rationale. To instill such reasoning insights into the student model, we then perform multi-depth feature distillation by aligning these four reasoning anchors with representations across different layers of the student. Furthermore, logit distillation is employed to align the student's output distribution with the teacher's soft probabilities, while standard cross-entropy loss against ground-truth labels optimizes task-specific classification. During inference, the student model predicts conversational stances directly without generating explicit reasoning chains.

\subsection{Structured CoT Prompt}
CSD requires interpreting how an utterance relates to a specified target within its conversational context. In particular, indirect references, reply relationships, sarcasm, and other implicit pragmatic expressions could make the intended stance difficult to determine from surface-level cues alone. To guide the teacher LLM in analyzing these contextual factors, we design a structured CoT prompt consisting of the following three reasoning stages.

\textbf{Step 1: Target and Reference Resolution.} 
Identify the specified target and determine how the current utterance refers to it, either directly or indirectly.

\textbf{Step 2: Contextual and Pragmatic Meaning Interpretation.}
Use the conversation history to determine the communicative intentions and implicit meaning of the current comment, including support, criticism, questioning, mockery, and sarcasm in relation to the specified target.

\textbf{Step 3: Evidence Integration and Directional Stance Decision.} 
Integrate the evidence obtained from the preceding stages and classify the stance as \textit{favor}, \textit{against}, or \textit{none}.

For each utterance $u_i$, the teacher LLM generates a three-stage reasoning trajectory and a stance prediction:
\begin{equation}
    (R^{T}, y^{T})
      = \mathrm{LLM}_{T}\bigl(P_{T\text{-}cot}(t, c_i, u_i)\bigr),
\label{eq:teacher_generation}
\end{equation}
where $P_{T\text{-}cot}$ denotes the structured CoT prompt for CSD, $R^{T} = (R_{1}, R_{2}, R_{3})$ is the generated three-stage reasoning trajectory, and $y^{T}$ is the predicted stance label.

Each of the three generated reasoning stages ends with a special marker $⟨step\_end⟩$, with the final stance label appended after the third stage. These markers explicitly delineate the ends of the reasoning stages, enabling the extraction of hidden states at the corresponding stage boundaries for subsequent reasoning anchor construction.

\subsection{Reasoning Anchor Construction}
\textbf{Quality Filtering.}
Teacher reasoning outputs are retained only if they contain exactly three structurally complete reasoning stages, each terminated by the marker $⟨step\_end⟩$, and produce a correct stance prediction.
Since RADI distills hidden representations rather than requiring the student to explicitly reproduce textual rationales, we do not impose additional manual verification of the intermediate reasoning text. Even when individual steps contain textual noise, the overall trajectories may still provide useful contextual information for stance prediction. This relaxed filtering strategy avoids exhaustive manual inspection, enabling scalable data construction while preserving a sizable set of distillation samples.

\textbf{Teacher Reasoning Anchors.} RADI extracts four reasoning anchors from each retained teacher trajectory: three reasoning stage anchors corresponding to the terminal tokens of the three reasoning stages, and one answer anchor corresponding to the position used to predict the final stance label. Since the teacher LLM generates reasoning autoregressively, each stage-boundary hidden state incorporates both the original conversational input and the preceding reasoning context. The teacher's progressive analysis of conversational relationships and implicit stance cues is thus reflected in these hidden representations. By leveraging hidden states at these critical stage boundaries, we obtain reasoning anchors that capture teacher's contextual analysis throughout the reasoning trajectory.

Let ${\bf{H}}_{T}^{(\ell)}[p] \in \mathbb{R}^{d_T}$ denote the teacher hidden state at token position $p$ in layer $\ell \in \{1,\ldots,N_T\}$, where $N_T$ is the number of teacher layers and $d_T$ is the teacher hidden dimension. 
For reasoning stage $r \in \{1,2,3\}$, let $p_r$ denote the position of the final token in the corresponding marker $⟨step\_end⟩$. We extract the hidden state at this marker position from the final Transformer layer ($N_T$) as the reasoning anchor for stage $r$:
\begin{equation}
{\bf{h}}_{T}^{r}={\bf{H}}_{T}^{(N_T)}[p_r]
\label{eq:teacher_reasoning_anchor}.
\end{equation}

To capture the teacher's final task-oriented decision state, we further extract an answer anchor from the final Transformer layer at the position immediately preceding the final stance label. The answer anchor is defined as:
\begin{equation}
{\bf{h}}_{T}^{A}={\bf{H}}_{T}^{(N_T)}[p_A],
\label{eq:teacher_answer_representation}
\end{equation}
where $p_A$ denotes the answer prediction position.

These four teacher reasoning anchors ${\bf{h}}_T^1$, ${\bf{h}}_T^2$, ${\bf{h}}_T^3$, and ${\bf{h}}_T^A$ are then aligned with progressively deeper student layers, enabling the implicit transfer of stage-wise reasoning knowledge into the student model.

\subsection{Implicit Reasoning Distillation}
The student LLM is conditioned on an answer-only prompt to directly predict the stance label without generating reasoning. Let ${\bf{H}}_{S}^{(\ell)}[q]\in\mathbb{R}^{d_S}$ denote the student hidden state at token position $q$ in layer $\ell\in\{1,\ldots,N_S\}$, where $N_S$ is the number of student layers and $d_S$ is the student hidden dimension. Here, $q$ denotes the position of the final token in the answer prefix, whose hidden state is used to predict the stance label. We select three progressively deeper student layers, $\ell_1, \ell_2$, and $\ell_3$, satisfying $1 \leq \ell_1 < \ell_2 < \ell_3 < N_S$, to align with the teacher's three reasoning anchors. These intermediate student representations are denoted as:
\begin{equation}
{\bf{h}}_S^r={\bf{H}}_S^{(\ell_r)}[q],
\label{eq:student_reasoning_representation}
\end{equation}
where $r \in \{1,2,3\}$.

Similarly, the student answer representation is extracted from the same token position in the final student layer:
\begin{equation}
{\bf{h}}_S^A={\bf{H}}_S^{(N_S)}[q].
\label{eq:student_answer_representation}
\end{equation}

\textbf{Reasoning Feature Distillation.} We perform feature
distillation by aligning these four reasoning anchors with progressively deeper student layers. The feature distillation loss is defined as:
\begin{equation}
\begin{aligned}
\mathcal{L}_{feat}
=
\frac{1}{|\mathcal{D}^{+}|}
\sum_{i\in\mathcal{D}^{+}}
\Bigg[
&
\frac{1}{3}
\sum_{r=1}^{3}
\mathcal{D}_{\mathrm{align}}
\left(
P_r({\bf{h}}_{S,i}^{r}),
{\bf{h}}_{T,i}^{r}
\right)
\\
&
+
\mathcal{D}_{\mathrm{align}}
\left(
P_A({\bf{h}}_{S,i}^{A}),
{\bf{h}}_{T,i}^{A}
\right)
\Bigg],
\end{aligned}
\label{eq:feature_distillation}
\end{equation}
where $\mathcal{D}^+$ represents the set of training samples whose teacher outputs pass the quality filtering, $P_r$ and $P_A$ are linear projection heads that project the student representations into the teacher's hidden dimension, and $\mathcal{D}_{\mathrm{align}}(\cdot,\cdot)$ denotes the cosine distance between the projected student representation and the corresponding teacher anchor.

The first term aligns intermediate student representations with the corresponding teacher anchors, providing depth-wise feature supervision informed by the teacher's reasoning at different stages. The second term aligns
the final answer representations of the student and teacher, offering complementary guidance that captures the teacher's final stance prediction.
Together, these alignment terms transfer stage-wise reasoning information and final decision knowledge through unified intermediate- and final-layer supervision.

\textbf{Answer Logit Distillation.} We employ logit distillation to align the student's output distribution with the teacher's soft probabilities. The logits of the teacher and student are respectively given by:
\begin{align}
{\bf{z}}_T=\mathrm{LMHead}_{T}({\bf{h}}_{T}^{A}), \label{eq:teacher_logits}\\
{\bf{z}}_S=\mathrm{LMHead}_S({\bf{h}}_S^A), \label{eq:student_logits}
\end{align}
where $\mathrm{LMHead}$ denotes the language modeling head of the respective models. 

To reduce storage costs, we retain the token set $V_i^K$ corresponding to the top-$K$ values in the teacher logits ${\bf{z}}_{T,i}$ for each utterance $u_i$. The teacher probabilities are normalized over $V_i^K$, while the student probabilities are normalized over the complete vocabulary $V$:
\begin{equation}
p_{T,i}(v)
=
\frac{\exp({\bf{z}}_{T,i}^{v}/\tau)}
{\sum_{w\in V_i^K}\exp({\bf{z}}_{T,i}^{w}/\tau)},
\label{eq:teacher_distribution}
\end{equation}
\begin{equation}
p_{S,i}(v)
=
\frac{\exp({\bf{z}}_{S,i}^{v}/\tau)}
{\sum_{w\in{V}}\exp({\bf{z}}_{S,i}^{w}/\tau)},
\label{eq:student_distribution}
\end{equation}
where $\tau$ denotes the distillation temperature and $v$ indexes a token in the vocabulary $V$.

The logit distillation loss is defined as:
\begin{equation}
\mathcal{L}_{logit}
=
\frac{1}{|\mathcal{D}^{+}|}
\sum_{i\in\mathcal{D}^{+}}
\sum_{v\in V_i^K}
p_{T,i}(v)
\log
\frac{p_{T,i}(v)}
{p_{S,i}(v)}.
\label{eq:logit_distillation}
\end{equation}
This loss transfers decision-level knowledge from the teacher's predictive distribution, complementing the representation-level supervision provided by the reasoning anchors.

\textbf{Overall Loss.}
The overall training loss is formulated as:
\begin{equation}
\mathcal{L}_{total}
=
\mathcal{L}_{ce}
+
\lambda_{feat}\mathcal{L}_{feat}
+
\lambda_{logit}\mathcal{L}_{logit},
\label{eq:overall_objective}
\end{equation}
where $\lambda_{feat}$ and $\lambda_{logit}$ control the contributions of feature distillation and logit distillation, respectively. The cross-entropy loss $\mathcal{L}_{ce}$ is computed over all training samples to directly optimize the stance detection task, whereas the two distillation losses are computed only on $\mathcal{D}^{+}$ to leverage quality-filtered teacher supervision.
\section{Experiments}
\subsection{Experimental setup}

\textbf{Datasets and Metrics.} We conduct experiments on two CSD datasets: MT-CSD \cite{niu2024challenge} and C-MTCSD \cite{niu2025c}. The statistics of the two datasets are listed in Table~\ref{tab:dataset_statistics}. \textbf{MT-CSD} is an English dataset collected from Reddit, comprising $218$ multi-turn conversation threads with $15,505$ utterances across five targets: Bitcoin, Tesla, SpaceX, Biden, and Trump. Of these utterances, $218$ correspond to source posts and $15,287$ to reply comments. Each utterance is annotated with one of three stance labels: \textit{against}, \textit{favor}, or \textit{none}. \textbf{C-MTCSD} is a Chinese dataset collected from Sina Weibo. It consists of $452$ conversations with $24,264$ utterances across five targets: iPhone 15 (i15), Apollo Go (AG), Pre-made Meals (PM), Naked Resignation (NR), and Non-marriage Doctrine (ND). These utterances comprise $452$ source posts and $23,812$ reply comments. Consistent with MT-CSD, C-MTCSD adopts the same three stance labels to classify each utterance toward a specific target. Following previous studies \cite{zhu2022enhancing, yan2025collaborative}, we adopt $F_{avg}$ as the evaluation metric for each individual target, defined as the macro-average of the $F_1$ scores for the \textit{favor} and \textit{against} classes. The overall performance is reported as the average of $F_{avg}$ scores across all targets.
\begin{table}[!t]
    \caption{Statistics of the two datasets.}
    \centering
    \small
    \renewcommand{\arraystretch}{1.05}
    \setlength{\tabcolsep}{3pt}
    \begin{tabular}{@{}lcccrrrc@{}}
        \toprule
        \multirow{2}{*}{Datasets}
        & \multicolumn{3}{c}{\# Conversations}
        & \multicolumn{3}{c}{\# Utterances}
        & \multirow{2}{*}{Avg. Turns} \\
        \cmidrule(lr){2-4}
        \cmidrule(lr){5-7}
        & \multicolumn{1}{c}{Train}
        & \multicolumn{1}{c}{Valid}
        & \multicolumn{1}{c}{Test}
        & \multicolumn{1}{c}{Train}
        & \multicolumn{1}{c}{Valid}
        & \multicolumn{1}{c}{Test}
        & \\
        \midrule
        MT-CSD  & 150 & 33 & 35 & 10,925 & 2,209 & 2,371 & 4.81   \\
        C-MTCSD & 314 & 68 & 70 & 17,102 & 3,664 & 3,498 & 3.13 \\
        \bottomrule
    \end{tabular}
    \label{tab:dataset_statistics}
\end{table}

\textbf{Baselines.} 
We compare RADI with the following two categories of baselines. (1) Task-specific stance detection methods: \textbf{JointCL} \cite{liang2022jointcl} combines stance-level and target-aware contrastive learning; \textbf{KEPrompt} \cite{huang2023knowledge} incorporates external knowledge through prompt tuning; \textbf{Branch-BERT} \cite{li2023improved} models contextual information from conversation branches; \textbf{GLAN} \cite{niu2024challenge} captures global and local dependencies in multi-turn conversations; and \textbf{MRGKD} \cite{wang2025more} distills multi-agent reasoning knowledge into smaller language models.
(2) Zero-shot LLMs: \textbf{Kimi-K2.6} \cite{moonshot2026kimik26}, \textbf{GLM-5.1} \cite{zeng2026glm}, and \textbf{Qwen3-32B} \cite{yang2025qwen3} are used directly for zero-shot inference. 
In addition, we include \textbf{SFT-LoRA}, a baseline obtained by applying LoRA-based supervised fine-tuning to Qwen3-8B \cite{yang2025qwen3}. We also conduct a comparison with \textbf{CODI} \cite{shen2025codi}, an implicit CoT distillation method that learns continuous latent reasoning through self-distillation from explicit CoT.

\textbf{Implementation Details.}
We implement the proposed RADI using the LLaMA-Factory \cite{zheng2024llamafactory} framework. We adopt Qwen3-32B and Qwen3-8B \cite{yang2025qwen3} as the teacher and student models, respectively. For feature distillation, we align the representations at student layers $\ell_1=9$, $\ell_2=18$, and $\ell_3=27$ with the teacher's three reasoning anchors. For logit distillation, we retain the top $K=50$ vocabulary logits from the teacher. The loss weights $\lambda_{feat}$ and $\lambda_{logit}$ are both set to $0.5$, with a distillation temperature of $\tau=2$. For parameter‑efficient fine‑tuning, we apply LoRA \cite{hu2022lora} to all linear modules of the student model, with rank $r=8$ and scaling factor $\alpha=16$. We train the student model for $3$ epochs using a learning rate of $1e-4$ with cosine decay and a warmup ratio of $0.1$. The batch size is set to $8$, and the maximum input length is set to $1,024$ for the two datasets. All experiments are conducted on eight NVIDIA GeForce RTX 4090 GPUs, and all results are averages of $3$ independent runs.
\begin{table*}[!t]
\caption{In-target results (\%) on the MT-CSD and C-MTCSD datasets. The best results are \textbf{bolded}, and the second-best are \underline{underlined}.} 
\centering
\small             
\renewcommand{\arraystretch}{1.05}
\setlength{\tabcolsep}{6pt}
\begin{tabular}{lccccccccccccc}
\toprule
\multirow{2}{*}{Method} & \multicolumn{6}{c}{MT-CSD}                                &  & \multicolumn{6}{c}{C-MTCSD}                            \\ \cmidrule(lr){2-7} \cmidrule(l){9-14} 
                        & Biden          & Bitcoin & SpaceX & Tesla & Trump & Overall   &  & i15   & AG    & PM    & NR             & ND    & Overall   \\ \hline
JointCL                  & 29.58          & 52.57   & 55.03  & 31.42 & 35.04 & 40.73 &  & 56.19 & 63.39 & 60.03 & 68.83          & 45.55 & 58.80 \\
KEPrompt                & 31.08          & 53.22   & 50.91  & 45.64 & 43.64 & 44.90 &  & 52.85 & 64.63 & 64.17 & 70.13          & 51.34 & 60.62 \\
Branch-BERT             & 27.73          & 49.17   & 37.97  & 37.14 & 43.07 & 39.02 &  & 52.13 & 69.67 & 65.25 & 61.13          & 45.67 & 58.77 \\
GLAN                    & 38.15          & 56.95   & 55.98  & 52.38 & \underline{48.91} & 50.47 &  & 63.20 & 73.05 & 66.52 & 71.45          & 56.27 & 66.10 \\
MRGKD                   & \underline{43.70}          & 59.25   & 56.73  & 56.71 & 44.90 & 52.26 &  & -     & -     & -     & -              & -     & -     \\ \hline
Kimi-K2.6               & 33.00          & 51.76   & 59.30  & 52.29 & 27.44 & 44.76 &  & 62.13 & 74.61 & 67.25 & 75.77          & 50.57 & 66.07 \\
GLM-5.1                  & \textbf{44.03} & \underline{60.38}   & 56.78  & 50.64 & 34.66 & 49.30 &  & 73.29 & 75.51 & 69.05 & \textbf{84.42} & 53.05 & 71.06 \\
Qwen3-32B & 41.10 & 49.34 & 54.80 & 49.28 & 28.41 & 44.59  & &  56.30 &  59.34 &  66.48 &  73.47 & 33.84 & 57.89 \\ \hline
SFT-LoRA &
  33.41 &
  58.33 &
  70.23 &
  61.71 &
  44.44 &
  53.62 &
   &
  75.21 &
  \underline{82.20} &
  \textbf{81.87} &
  83.28 &
  73.49 &
  79.21 \\ 
CODI                 & 31.74 & 58.60   & \underline{70.36}  & \textbf{62.04} & 47.05 & \underline{53.96} &  & \underline{75.98} & 81.63 & 80.48 & 83.45 & \underline{74.51} & \underline{79.21} \\  
  \hline
\textbf{RADI (Ours)} &
  42.39 &
  \textbf{63.13} &
  \textbf{70.61} &
  \underline{61.88} &
  \textbf{52.51} &
  \textbf{58.10} &
  \textbf{} &
  \textbf{77.50} &
  \textbf{82.67} &
  \underline{81.69} &
  \underline{83.54} &
  \textbf{76.52} &
  \textbf{80.38} \\ 
w/o $\mathcal{L}_{feat}$ & 39.71 & 62.88 & 70.83 & 61.04 & 51.36 & 57.16  & &  75.32 &  81.28 &  81.40 &  82.54 & 76.35 & 79.38 \\
  w/o $\mathcal{L}_{feat\_step}$  & 39.48 & 63.37   & 70.59  & 61.46 & 52.25 & 57.43  &  & 77.19 & 82.55 & 80.73 & 83.07 & 75.85 & 79.88 \\
  w/o $\mathcal{L}_{feat\_ans}$  & 41.96 & 62.79   & 71.09  & 61.94 & 49.69 & 57.49  &  & 77.33 & 81.72 & 81.63 & 82.11 & 75.13 & 79.58 \\
  w/o $\mathcal{L}_{logit}$ & 39.81 & 61.34   & 71.69  & 61.40 & 47.20 & 56.29 &  & 76.28 & 82.26 & 80.85 & 83.56 & 75.55 & 79.70 \\
  \bottomrule
\end{tabular}%
\label{tab:main_results}
\end{table*}
\subsection{Main Results}
\textbf{In-Target Stance Detection.}
Table~\ref{tab:main_results} presents the in-target results of RADI and the baselines on the MT-CSD and C-MTCSD datasets. RADI achieves an overall performance of 58.10\% on MT-CSD and 80.38\% on C-MTCSD, outperforming both task-specific methods and zero-shot LLMs. Compared with SFT-LoRA using the same Qwen3-8B backbone, RADI yields consistent improvements across nearly all targets on both datasets, with particularly notable gains of 8.98\% on Biden and 8.07\% on Trump in MT-CSD. These results demonstrate the advantage of our implicit reasoning distillation over direct fine-tuning. 
Moreover, RADI outperforms the implicit distillation baseline CODI by 4.14\% and 1.17\% in overall performance on MT-CSD and C-MTCSD, respectively. Notably, it achieves higher scores on four of the five targets on MT-CSD and all five on C-MTCSD.
These findings validate the effectiveness of implicit CoT distillation guided by stage-boundary reasoning anchors for CSD.
\newcolumntype{Y}{>{\centering\arraybackslash}X}
\begin{table}[!t]
\caption{Cross-target results on the MT-CSD dataset.}
\centering
\small
\setlength{\tabcolsep}{1.5pt}
\renewcommand\arraystretch{1.05}
\begin{tabularx}{\columnwidth}{@{}l *{5}{Y}@{}}
\toprule
Target & GLAN & MRGKD & \shortstack[c]{SFT-\\[-0.5ex]LoRA} & CODI & RADI \\ 
\hline
\rowcolor{gray!25} \multicolumn{6}{l}{\textbf{\textit{In-domain}}} \\
SpaceX $\rightarrow$ Tesla & 40.08 & 46.31 & 57.01 & \textbf{61.36} & \underline{57.77} \\
Tesla $\rightarrow$ SpaceX & 40.85 & 52.49 & 57.78 & \underline{63.66} & \textbf{65.18} \\
Biden $\rightarrow$ Trump & 31.56 & \underline{34.85} & 27.46 & 23.05 & \textbf{37.54} \\
Trump $\rightarrow$ Biden & 30.10 & \textbf{36.46} & 24.82 & 26.10 & \underline{36.19} \\
\hline
\rowcolor{gray!25} \multicolumn{6}{l}{\textbf{\textit{Cross-domain}}} \\
Bitcoin $\rightarrow$ SpaceX & 40.56 & 54.16 & \underline{56.58} & 54.57 & \textbf{58.01} \\
Bitcoin $\rightarrow$ Tesla & 38.49 & 46.07 & 52.78 & \underline{53.16} & \textbf{53.22} \\
Bitcoin $\rightarrow$ Biden & 28.78 & 40.09 & 39.73 & \underline{40.38} & \textbf{42.94} \\
Bitcoin $\rightarrow$ Trump & 30.12 & 35.57 & \textbf{39.31} & 38.33 & \underline{38.94} \\
Tesla $\rightarrow$ Bitcoin & 30.18 & \textbf{51.17} & 40.76 & 42.75 & \underline{47.50} \\
Trump $\rightarrow$ Bitcoin & 29.39 & \textbf{53.04} & 40.54 & 41.59 & \underline{50.49} \\
SpaceX $\rightarrow$ Trump & 32.40 & \textbf{43.81} & 34.71 & 39.08 & \underline{42.57} \\
Trump $\rightarrow$ SpaceX & 27.73 & 53.10 & 57.57 & \textbf{64.23} & \underline{60.05} \\
\bottomrule
\end{tabularx}
\label{tab:cross-target MTCSD}
\end{table}

\begin{table}[!t]
\caption{Cross-target results on the C-MTCSD dataset.}
\centering
\small
\renewcommand{\arraystretch}{1.05}
\setlength{\tabcolsep}{5pt}
\begin{tabular}{cccccc}
\toprule
Target & KEPrompt  & GLAN           & SFT-LoRA & CODI  & RADI           \\ \hline
i15 $\rightarrow$ AG & 42.46    & 46.63       & \underline{61.27}          & 27.64 & \textbf{61.41} \\
AG $\rightarrow$ i15 & 38.05    & 45.38       & \underline{65.64}          &  57.12 & \textbf{68.54} \\
NR $\rightarrow$ ND  & 36.68    & 41.74       & \underline{47.53}          &  47.53 & \textbf{51.92} \\
ND $\rightarrow$ NR  & 39.19    & 47.20       & 77.27          &  \underline{78.30} & \textbf{81.69} \\
AG $\rightarrow$ ND  & 32.38    & \textbf{39.95}       & 37.69             &  33.58 & \underline{38.64}    \\ \bottomrule
\end{tabular}%
\label{tab:cross-target CMTCSD}
\end{table}

\textbf{Cross-Target Stance Detection.}
We also evaluate the generalization of RADI to unseen targets, and the results are reported in Tables~\ref{tab:cross-target MTCSD} and Tables~\ref{tab:cross-target CMTCSD}. On MT-CSD, RADI outperforms most baselines in both in-domain and cross-domain scenarios. Within the political domain, it exceeds SFT-LoRA by 10.08\% on Biden$\rightarrow$Trump and 11.37\% on Trump$\rightarrow$Biden, showing that its strong performance transfers across distinct political targets. Crucially, this advantage persists across domains, with RADI outperforming SFT-LoRA by 9.95\% on Trump$\rightarrow$Bitcoin and 7.86\% on SpaceX$\rightarrow$Trump. These observations indicate that RADI transfers the teacher's multi-stage contextual reasoning to the student model, supporting its generalization under both target and domain shifts.
On C-MTCSD, our proposed framework surpasses both SFT-LoRA and CODI across all evaluated cross-target settings. Compared with SFT-LoRA, it achieves comparable gains of 4.39\% on NR$\rightarrow$ND and 4.42\% on ND$\rightarrow$NR. In contrast, the improvement reaches 2.90\% on AG$\rightarrow$i15 versus only 0.14\% on i15$\rightarrow$AG, indicating that the transfer benefit varies across target pairs. Overall, these findings demonstrate that RADI generalizes effectively to unseen targets.

\begin{table*}[!t]
\caption{Performance of the teacher and student models under different teacher prompting strategies. Students are trained only with answer logit distillation $\mathcal{L}_{logit}$ and cross-entropy loss $\mathcal{L}_{ce}$.} 
\centering
\small             
\renewcommand{\arraystretch}{1.05}
\setlength{\tabcolsep}{6pt}
\begin{tabular}{lccccccccccccc}
\toprule
\multirow{2}{*}{Teacher Prompt} & \multicolumn{6}{c}{MT-CSD}                                &  & \multicolumn{6}{c}{C-MTCSD}                            \\ \cmidrule(lr){2-7} \cmidrule(l){9-14} 
                        & Biden          & Bitcoin & SpaceX & Tesla & Trump & Overall   &  & i15   & AG    & PM    & NR             & ND    & Overall   \\ \hline
\rowcolor{gray!25} \multicolumn{14}{l}{\textbf{\textit{Teacher: Qwen3-32B}}} \\
Direct Inference  & 41.10 & 49.34 & 54.80 & 49.28 & 28.41 & 44.59  & &  56.30 &  59.34 &  66.48 &  73.47 & 33.84 & 57.89 \\
Vanilla CoT   &  29.33 &  53.40 & 57.90 &  54.01 &  44.29 & 47.79 & & 65.64 &  54.33 &  65.97 & 74.07 & 47.03 & 61.41 \\
Structured CoT    & 41.14          & 57.75   & 56.59  & 49.88 & 41.58 & 49.39 &  & 74.95 & 73.50 & 65.84 & 73.65          & 57.27 & 69.04 \\
\hline
\rowcolor{gray!25} \multicolumn{14}{l}{\textbf{\textit{Student: Qwen3-8B ( RADI w/o $\mathcal{L}_{feat}$)}}} \\ 
Direct Inference      & 31.47  & 51.05   & 64.53  & 61.24 & 51.05 & 51.87  &  & 73.86 & 79.23 & 76.41 & 83.18  & 67.84 & 76.10 \\
Vanilla CoT  & 33.93 & 58.85   & 67.13  & 63.33 & 48.17 & 54.28 &  & 75.16 & 81.34 & 81.46 & 84.44 & 74.10 & 79.30 \\

Structured CoT & 39.71 & 62.88 & 70.83 & 61.04 & 51.36 & 57.16  & &  75.32 &  81.28 &  81.40 &  82.54 & 76.35 & 79.38 \\
  \bottomrule
\end{tabular}%
\label{tab:prompt_compare}
\end{table*}
\subsection{Ablation Study}
\textbf{Effect of Structured CoT Prompt.}
To evaluate the effectiveness of the proposed structured CoT prompt for CSD, we compare it with direct inference and vanilla CoT using the same Qwen3-32B teacher. As shown in Table~\ref{tab:prompt_compare}, 
the structured CoT prompt achieves the best overall performance on both datasets, outperforming direct inference by 4.80\% on MT-CSD and 11.15\% on C-MTCSD, and surpassing vanilla CoT by 1.60\% and 7.63\%, respectively. 
These results demonstrate the benefit of explicitly structuring teacher reasoning around three task-relevant stages. 

Furthermore, to examine whether structured prompting provides more effective supervision for student learning, we train Qwen3-8B students using answer logit distillation $\mathcal{L}_{logit}$ and cross-entropy loss $\mathcal{L}_{ce}$, with teacher logits obtained under the corresponding prompting strategies. Since direct inference and vanilla CoT lack explicit reasoning stage boundaries, we exclude feature distillation $\mathcal{L}_{feat}$ to ensure a fair comparison. Structured CoT improves student performance over direct inference by 5.29\% on MT-CSD and 3.28\% on C-MTCSD. Compared with vanilla CoT, it yields a 2.88\% gain on MT-CSD, while achieving comparable performance on C-MTCSD. These findings indicate that the proposed structured prompting not only enhances the teacher's own predictions but also produces more informative supervision for the student, delivering consistent gains over direct inference on both datasets and a clear advantage over vanilla CoT on MT-CSD.

More broadly, these results highlight the distinction between a teacher's predictive performance and its value as a source of distillation supervision. RADI selects structurally valid rationales with correct answers to construct reasoning anchors, thereby transferring intermediate contextual reasoning signals in addition to final prediction representations. By combining this anchor-guided feature alignment with answer logit distillation and ground-truth supervision, RADI enables the student to leverage the teacher's task-relevant reasoning without requiring the teacher to outperform the student.

\textbf{Effect of Distillation Losses.}
To investigate the individual contributions of reasoning feature distillation $\mathcal{L}_{feat}$ and answer logit distillation $\mathcal{L}_{logit}$, we ablate each objective separately. 
As shown in Table~\ref{tab:main_results}, removing $\mathcal{L}_{feat}$ degrades overall performance by 0.94\% on MT-CSD and 1.00\% on C-MTCSD. 
This decline suggests that aligning the teacher's four reasoning anchors with progressively deeper student layers helps the student capture multi-stage contextual and pragmatic information in its internal representations, enabling accurate stance inference without generating explicit reasoning chains. Similarly, removing $\mathcal{L}_{logit}$ reduces performance by 1.81\% on MT-CSD and 0.68\% on C-MTCSD. This drop demonstrates that aligning the student's output distribution with the teacher's soft probabilities transfers predictive knowledge and directly guides stance classification. These results indicate that the two distillation losses play distinct yet complementary roles: $\mathcal{L}_{feat}$ provides depth-wise, representation-level supervision to help the student internalize stage-wise reasoning, whereas $\mathcal{L}_{logit}$ supplies output-space, decision-level guidance to refine final stance predictions. By combining these two losses with the cross-entropy loss, RADI achieves the best performance on both datasets.

\textbf{Effect of Reasoning Anchors.} 
We further isolate the contributions of reasoning stage and answer anchors by separately ablating the corresponding alignment terms in $\mathcal{L}_{feat}$. As reported in Table~\ref{tab:main_results}, omitting reasoning stage anchor alignments reduces the overall performance by 0.67\% on MT-CSD and 0.50\% on C-MTCSD. This decline highlights the benefit of guiding intermediate student layers with stage-boundary representations that reflect the teacher's progressive analysis of conversational context and implicit cues. Furthermore, removing answer anchor alignment lowers performance by 0.61\% and 0.80\%, respectively, indicating that aligning the student answer representation with the teacher's answer anchor transfers decision-related knowledge. Overall, these results demonstrate that the reasoning stage anchors provide intermediate layers with stage-specific contextual supervision, whereas the answer anchor refines the final-layer decision representation. Their complementary contributions enable the student to capture intermediate reasoning information and make more accurate stance predictions.

\subsection{Effect of Feature Distillation across Conversation Depths}
\begin{figure}[!t]
\centering
\subfloat[Results on MT-CSD]{%
  \includegraphics[width=0.39\columnwidth]{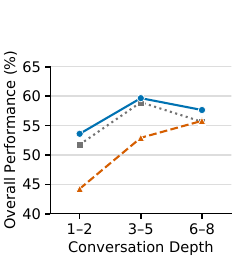}%
  \label{fig:sub_a}}%
\hspace{0.05\columnwidth} 
\subfloat[Results on C-MTCSD]{%
  \includegraphics[width=0.39\columnwidth]{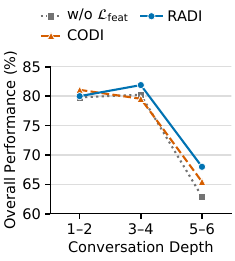}%
  \label{fig:sub_b}}
\vspace{2mm}
\subfloat[Gains on MT-CSD]{%
  \includegraphics[width=0.39\columnwidth]{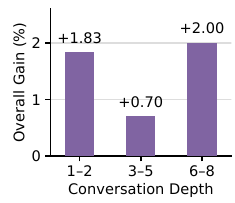}%
  \label{fig:sub_c}}%
\hspace{0.05\columnwidth} 
\subfloat[Gains on C-MTCSD]{%
  \includegraphics[width=0.39\columnwidth]{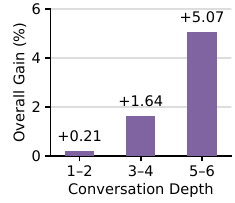}%
  \label{fig:sub_d}}
\caption{Performance and feature-distillation gains across conversation depths. (a)-(b): Overall performance of RADI, RADI without feature distillation (w/o $\mathcal{L}_{feat}$), and CODI on MT-CSD and C-MTCSD, respectively. (c)-(d): Corresponding gains from feature distillation, computed as the performance difference between RADI and w/o $\mathcal{L}_{feat}$.} 
\label{fig:fig_depth}
\end{figure}

To assess whether RADI's reasoning feature distillation helps the student better utilize conversational context for stance detection, we investigate its contribution across different conversation depths. 
Deeper conversations contain more historical utterances and therefore place greater demands on contextual modeling. 
We compare RADI with its variant without feature distillation (w/o $\mathcal{L}_{feat}$) and CODI, and the results are illustrated in Fig.~\ref{fig:fig_depth}. 
On MT-CSD, RADI consistently outperforms w/o $\mathcal{L}_{feat}$ across all depth groups, achieving a 2.00\% gain on the longest conversations. 
On C-MTCSD, although all three methods exhibit lower performance on conversations with 5--6 turns than on shallower ones, the performance gain of RADI over w/o $\mathcal{L}_{feat}$ increases substantially with conversation depth, from 0.21\% for 1--2 turns to 5.07\% for 5--6 turns. This trend suggests that representation-level supervision becomes particularly beneficial as conversational context grows deeper.
Compared with CODI, RADI achieves higher performance across all depth groups on MT-CSD and surpasses it by 2.33\% and 2.54\% in the medium and long conversation groups on C-MTCSD, respectively. 
These results highlight the effectiveness of using anchors derived from the teacher's multi-stage reasoning to guide student representation learning, particularly for stance detection in context-rich conversations.
\begin{figure}[!t]
\centering
\includegraphics[width=0.87\columnwidth]{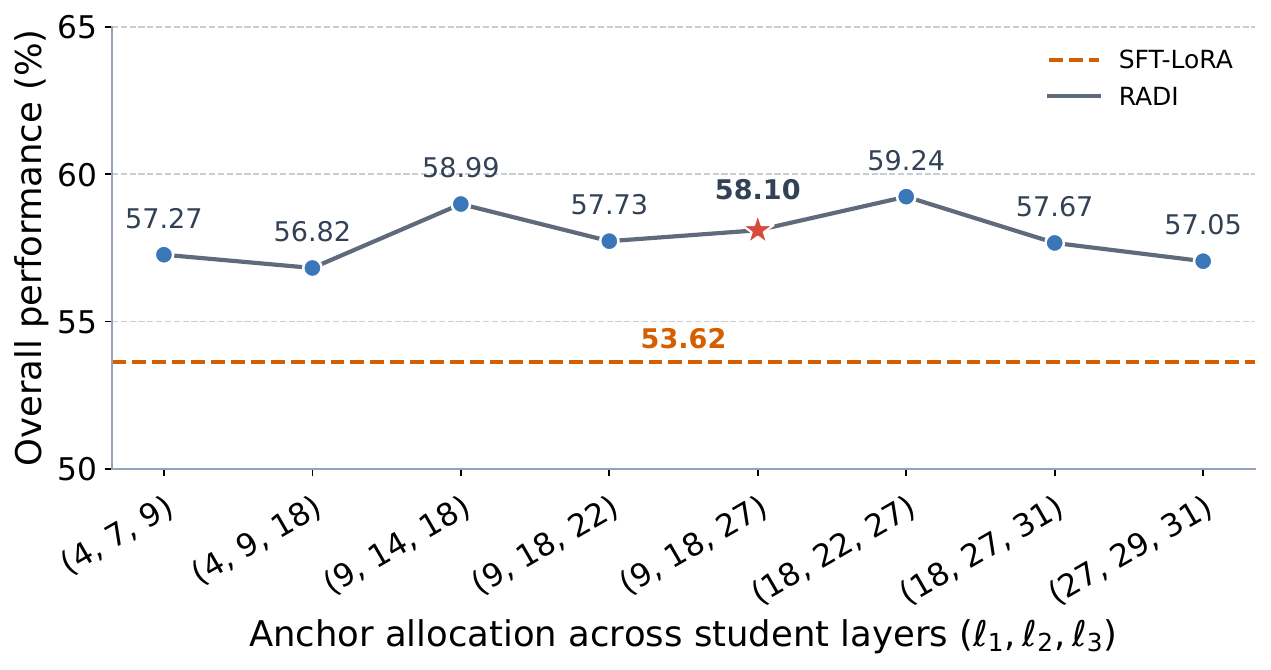}
\caption{Sensitivity of RADI to the allocation of the three reasoning stage anchors across student layers on the MT-CSD dataset.} 
\label{fig:Layer-strategy}
\end{figure}
\subsection{Analysis of Anchor Allocation across Student Layers}
We adopt $(\ell_1, \ell_2, \ell_3)=(9,18,27)$ as a simple, evenly spaced allocation of the three reasoning anchors across student layers. To assess the sensitivity of RADI to this choice, we evaluate alternative layer configurations on MT-CSD.
As shown in Fig.~\ref{fig:Layer-strategy}, overall performance ranges from 56.82\% to 59.24\%, with every configuration outperforming SFT-LoRA by at least 3.20\%. Our selected allocation achieves 58.10\%, improving over SFT-LoRA by 4.48\%. 
These results suggest that RADI performs consistently well across the tested configurations without relying on a uniquely optimal layer combination, supporting the evenly spaced allocation as a practical default.
\subsection{Generalization across LLMs}
To evaluate whether RADI remains effective across different LLM families, we conduct additional experiments using the Llama-3.1 series \cite{grattafiori2024llama}. Specifically, we employ Llama-3.1-70B-Instruct (AWQ INT4) as the teacher model and Llama-3.1-8B as the student model. As reported in Table~\ref{tab:cross-llms}, RADI achieves overall performance of 58.61\% on MT-CSD and 79.55\% on C-MTCSD, surpassing SFT-LoRA with the same student backbone by 3.86\% and 2.39\%, respectively. Notably, these improvements are observed on both the English and Chinese benchmarks. Together with the results obtained using Qwen3 models in Table~\ref{tab:main_results}, these findings indicate that RADI generalizes effectively across different LLMs for CSD.

\begin{table}[!t]
\caption{Results on the two datasets with Llama-3.1-70B-Instruct (AWQ INT4) as the teacher and Llama-3.1-8B as the student.}
    \centering
    \renewcommand\arraystretch{1.05}
    \setlength{\tabcolsep}{6pt}
    \begin{tabular}{lcc}
        \toprule
        Method & MT-CSD & C-MTCSD  \\ 
        \midrule
        SFT-LoRA & 54.75    & 77.16      \\ 
        RADI & \textbf{58.61}     & \textbf{79.55}    \\ 
        \bottomrule
    \end{tabular}
    \label{tab:cross-llms}
\end{table}

\begin{table}[!t]
    \centering
    \caption{Inference efficiency comparison. Total inference time and output token counts are reported for each test set, while latency is averaged per sample.}
    \label{tab:inference_efficiency}
    \setlength{\tabcolsep}{4pt}
    \renewcommand{\arraystretch}{1.05}
    \begin{tabular}{llccccc}
        \toprule
        Dataset
        & Method
        & \shortstack{Inference\\Time (h) } 
        & \shortstack{Latency (ms)\\Avg. / Sample} 
        & \shortstack{Token\\Counts } \\ 
        \midrule
         \multirow{4}{*}{MT-CSD} & Qwen3-32B &7.94	& 12,056 & 306,997 \\
         & SFT-LoRA 
                 &0.04 & 69 & 4,742   \\
              &CODI &0.27	& 410 & 9,484\footnotemark[2]  \\
             &RADI &0.04  & 69 & 4,742   \\
        \hline
          \multirow{4}{*}{C-MTCSD} & Qwen3-32B &9.72	& 10,005 & 376,124   \\
          & SFT-LoRA
                &0.06 & 64 & 6,996	   \\         
             &CODI &0.39  & 404 & 13,992\footnotemark[2]   \\
           &RADI  &0.06	  & 64 & 6,996	  \\
        \bottomrule
    \end{tabular}
\end{table}
\footnotetext[2]{For CODI, the reported counts denote total latent reasoning iterations.}

\begin{figure}[!t]
\centering
\subfloat[Biden]{\includegraphics[width=0.4\columnwidth]{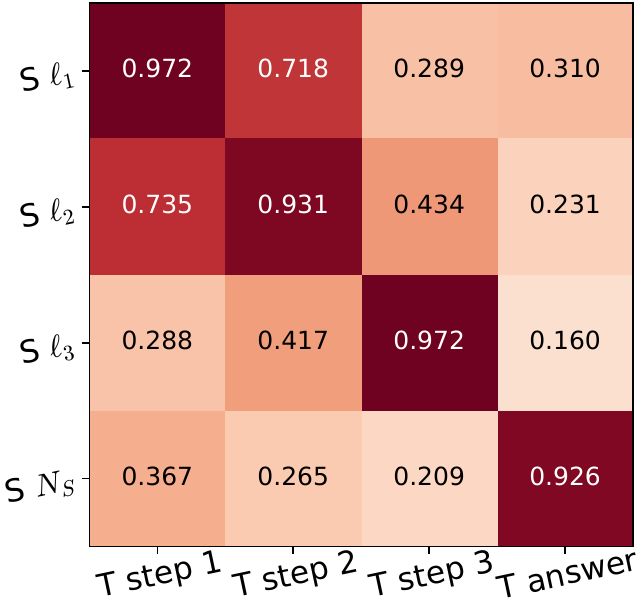}%
\label{fig:similar_Biden}}
\hspace{0.05\columnwidth}
\subfloat[SpaceX]{\includegraphics[width=0.4\columnwidth]{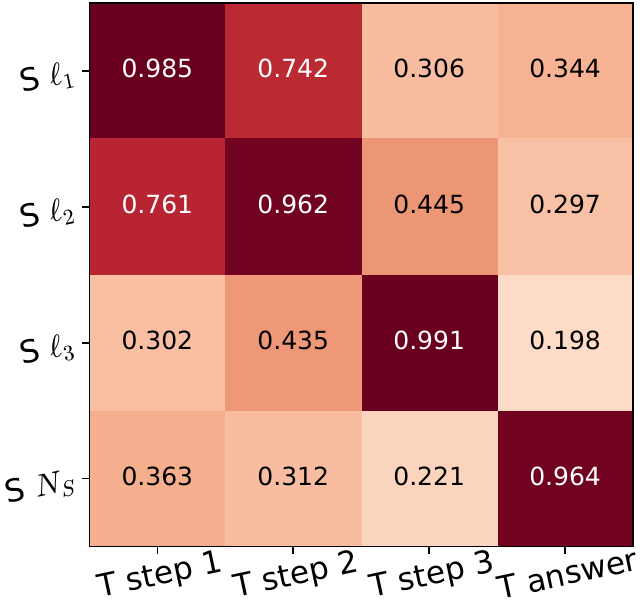}%
\label{fig:similar_Biden}}
\caption{Mean cosine similarity matrices between the projected student representations and the four teacher reasoning anchors.}
\label{fig:similar}
\end{figure}
\subsection{Analysis of Inference Efficiency}
To assess the inference efficiency of RADI, we compare it with SFT-LoRA, CODI, and the structured CoT teacher (Qwen3-32B) under a batch size of $1$. 
Table~\ref{tab:inference_efficiency} reports the total inference time, average per-sample latency, and total output token counts on MT-CSD and C-MTCSD. 
RADI achieves nearly identical latency to SFT-LoRA and generates the same number of output tokens on both datasets. This is expected because feature and logit distillation are performed only during training, allowing the student to directly predict stance labels without introducing additional inference overhead. 
Compared with CODI, RADI reduces average per-sample latency by over $83\%$ on both datasets, reflecting the advantage of direct prediction over multi-step latent reasoning iterations. The comparison with Qwen3-32B further highlights the practical deployment advantage of distilling teacher reasoning into a compact student. 
Specifically, inference on MT-CSD takes approximately $7.94$ hours with the structured CoT teacher, whereas RADI completes inference in only $0.04$ hours and generates substantially fewer output tokens by eliminating intermediate rationales. Together with the main results, these findings demonstrate that RADI achieves stronger stance detection performance while maintaining inference efficiency comparable to SFT-LoRA.

\subsection{Analysis of Multi-Depth Representation Alignment}
To investigate whether RADI effectively instills stage-wise reasoning representations into progressively deeper student layers, we analyze the alignment between student representations and teacher reasoning anchors. Specifically, we compute the pairwise mean cosine similarities between the four projected student representations and the four teacher reasoning anchors on the Biden and SpaceX test sets.
As shown in Fig.~\ref{fig:similar}, each projected student representation achieves the highest similarity with its designated teacher anchor on both targets, with all diagonal entries exceeding $0.92$. This consistent diagonal pattern provides empirical evidence that RADI's feature distillation establishes the intended layer-wise representation correspondence.

\begin{figure*}[!t]
\centering
\subfloat[SFT-LoRA]{\includegraphics[width=0.23\textwidth]{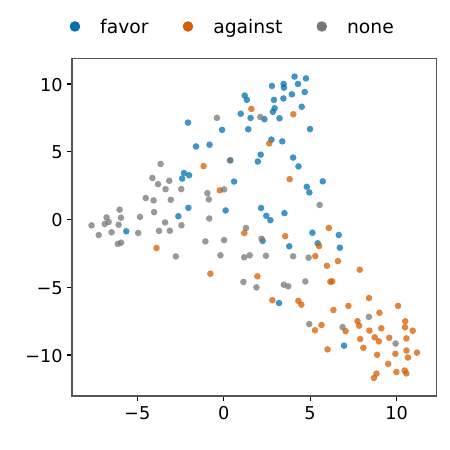}%
\label{fig:t-SNE-SFT}}
\hspace{0.1\columnwidth}
\subfloat[Without Feature Distillation]{\includegraphics[width=0.23\textwidth]{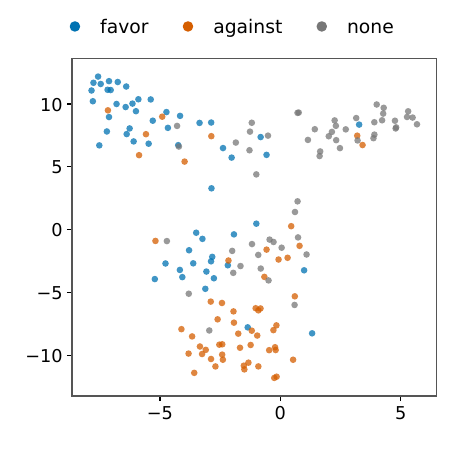}%
\label{fig:t-SNE-feat}}
\hspace{0.1\columnwidth}
\subfloat[RADI]{\includegraphics[width=0.23\textwidth]{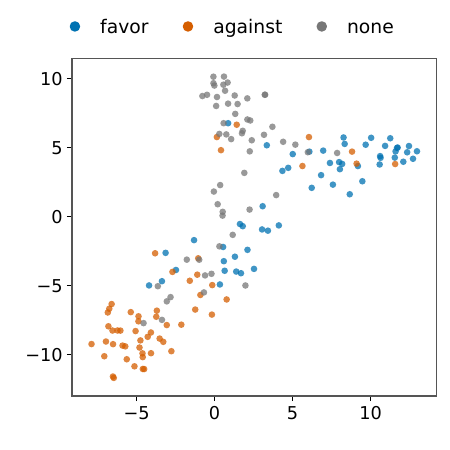}%
\label{fig:t-SNE-RADI}}
\caption{t-SNE visualization of stance representations for the Tesla test samples from the MT-CSD dataset.}
\label{fig:t-SNE}
\end{figure*}

\subsection{Visualization of Stance Representations}
We apply t-SNE to visualize the final-layer hidden states at the stance prediction position. Our comparison includes SFT-LoRA, RADI without feature distillation (w/o $\mathcal{L}_{feat}$), and RADI on the Tesla test samples from MT-CSD. As shown in Fig.~\ref{fig:t-SNE}, SFT-LoRA shows partial grouping by stance, although different categories exhibit noticeable overlap in several regions. The variant without feature distillation also forms recognizable clusters, yet \textit{favor} samples remain dispersed across multiple regions and overlap with other classes. In contrast, RADI produces clearer local groupings, with the three stance categories showing more distinct distribution patterns, although some overlap remains in certain regions. These visualizations provide qualitative evidence of a more discernible class structure in RADI's stance representations. Moreover, the contrast with the w/o $\mathcal{L}_{feat}$ variant suggests that feature distillation contributes to learning more separable representations for CSD.

\begin{figure}[!t]
  \centering
  \includegraphics[width=0.88\linewidth]{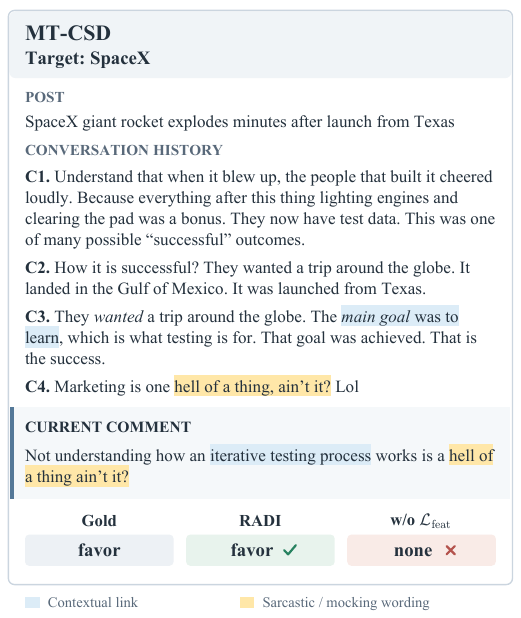}
  \caption {An example of stance detection in a conversation from the MT-CSD dataset.} 
  \label{fig:Case Study}
\end{figure}

\section{Case Study}
To demonstrate the contribution of feature distillation to interpreting context-dependent implicit stance, we compare RADI with its variant without feature distillation w/o $\mathcal{L}_{feat}$ on the SpaceX example in Fig.~\ref{fig:Case Study}. The conversation concerns whether the rocket launch constitutes a successful test. A preceding comment explains that the main goal was to learn, while another dismisses this explanation as marketing. The current comment echoes ``a hell of a thing'' from this criticism and invokes the iterative testing process to challenge the critic's understanding. Its mockery is directed at the critic, implicitly defending SpaceX's testing rationale. 
RADI correctly predicts \textit{favor}, whereas the variant without feature distillation misclassifies it as \textit{none}. This contrast illustrates the effectiveness of feature distillation in recognizing implicit support through conversational context and distinguishing criticism of an interlocutor from stance toward the target.

\section{Conclusion and Future Work}
In this paper, we propose RADI, an implicit CoT distillation framework that transfers structured teacher reasoning into student representations for CSD.
RADI employs a structured CoT prompt to guide a teacher LLM in generating three-stage reasoning alongside stance predictions, and extracts four hidden-state anchors at the stage boundaries and answer position from structurally valid, correct outputs.
Aligning these anchors with progressively deeper student layers, combined with answer logit distillation and cross-entropy supervision, enables the student to predict stances directly without generating intermediate rationales.
Extensive experiments on MT-CSD and C-MTCSD validate RADI under in-target and cross-target evaluations, showing overall performance gains and improved generalization across most target transfers, while ablation studies and analyses further verify the contributions of the structured CoT prompt and multi-depth anchor alignment.

Although our RADI provides supervision at multiple student depths, representation alignment alone does not establish whether the student effectively captures the teacher's stage-wise reasoning knowledge. 
Future work will combine layer-wise probing with controlled interventions on target references, conversational context, and pragmatic cues to examine what information is encoded across student layers and how it influences stance predictions. 
Beyond interpretability, we will investigate structure-aware reasoning anchor construction for more complex conversation threads, including long-context and branching multi-party conversations, where target-relevant evidence may be distributed across distant turns and different reply branches.

\section*{Acknowledgments}
This work is partially supported by the Natural Science Foundation of China (No.62502145), the Anhui Provincial Natural Science Foundation (No.2408085QF188), and the Fundamental Research Funds for the Central Universities (No.JZ2025HGTA0162, No.JZ2025HGQA0134).

\bibliographystyle{IEEEtran}
\bibliography{reference}
\end{document}